\documentclass[10pt,twocolumn,letterpaper]{article}

\usepackage[pagenumbers]{cvpr}

\usepackage{amsmath,amssymb}
\usepackage{booktabs}
\usepackage{colortbl,tabularx}
\newcommand{\rivet}{\textup{\textsc{Rivet}}}

\renewcommand{\rivet}{RIVEL}

\definecolor{cvprblue}{rgb}{0.21,0.49,0.74}
\usepackage[breaklinks,colorlinks,allcolors=cvprblue]{hyperref}

\hypersetup{
  pdftitle={RIVEL: From Intervention Responses to Visual Evidence for Frozen Vision-Language Models},
  pdfauthor={Chao Huang, Maodong Wu, Jinyi Xu, Peng Chen, Chengliang Liu, Wenqi Ren, Xiaochun Cao}
}

\def\confName{CVPR}
\def\confYear{2027}

\title{RIVEL: From Intervention Responses to Visual Evidence for Frozen Vision-Language Models}

\author{
Chao Huang\textsuperscript{1} \quad
Maodong Wu\textsuperscript{1} \quad
Jinyi Xu\textsuperscript{1} \quad
Peng Chen\textsuperscript{1} \\
Chengliang Liu\textsuperscript{2} \quad
Wenqi Ren\textsuperscript{1} \quad
Xiaochun Cao\textsuperscript{1} \\[0.45em]
\textsuperscript{1}Sun Yat-sen University \qquad
\textsuperscript{2}University of Macau
}

\begin{document}
\maketitle

\begin{abstract}
Fine-grained visual question answering requires locating question-relevant regions and interpreting local details in their scene context. A vision-language model’s internal response to an input intervention offers a localization cue, but its magnitude reflects sensitivity to the perturbation. We study how to use this signal to select evidence regions and organize them for answering.
We introduce RIVEL, a training-free inference method that uses the same frozen vision-language model to locate evidence and answer questions. RIVEL intervenes on semantic spans of the question and generates multiscale region proposals from the resulting visual feature responses. To establish a reference for local responses, it applies the same feature perturbation to each candidate region and its geometrically matched controls, then compares the model responses to select evidence. It then extracts local detail views from the source image and, when multiple regions must be examined together, constructs a contiguous view that preserves their relative layout. These views let the model answer using both local details and spatial context.
RIVEL improves answer accuracy on V*Bench and HR-Bench across multiple backbones. With Qwen3-VL-8B, it improves V*Bench accuracy by 8.38 percentage points over direct answering and by 2.10 percentage points over HiDe, the strongest baseline under the same evaluation protocol.
\end{abstract}

\section{Introduction}
\label{sec:intro}

Fine-grained visual question answering requires identifying the objects or details referred to in a question and interpreting them in the scene. Work on visual question answering has used complementary images to test whether answers depend on the image, scene graphs to construct compositional questions, and incidental text to test recognition of local details~\cite{goyal2017vqav2,hudson2019gqa,singh2019textvqa}. V*Bench and HR-Bench expose a further difficulty for vision-language models (VLMs). A cue needed to answer may occupy a small region of a high-resolution image, and its position relative to other regions may itself determine the answer~\cite{wu2024vstar,wang2024dc2}.

\begin{figure*}[t]
  \centering
  \includegraphics[width=\textwidth]{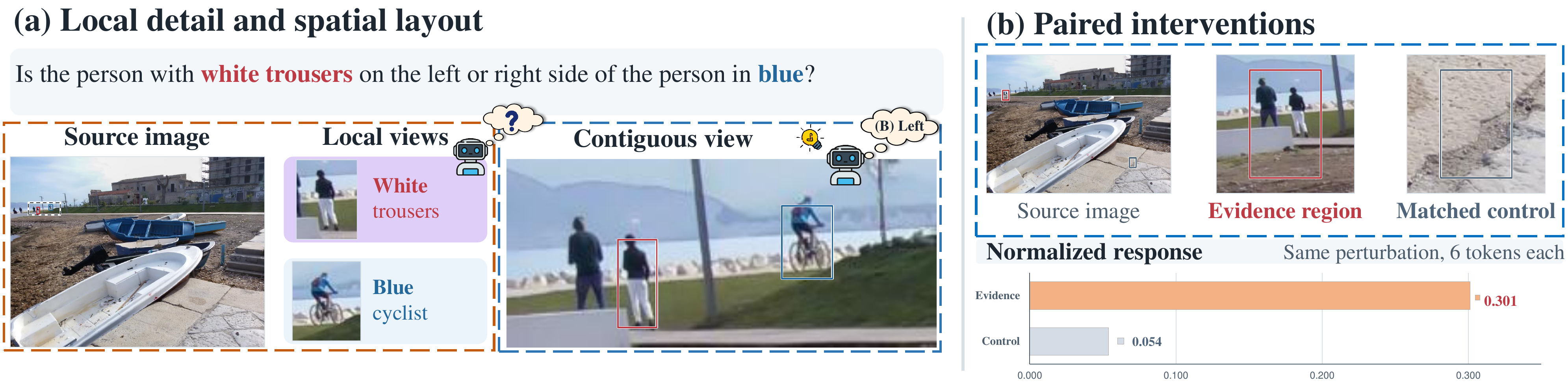}
  \captionsetup{skip=4pt}
  \caption{Visual evidence and paired interventions. (a) In a V*Bench
  example~\cite{wu2024vstar}, local crops reveal clothing details and a
  contiguous view preserves the relative positions of both people.
  (b) Applying the same feature perturbation to each of two geometrically
  matched six-token regions gives normalized responses of 0.301 for the
  evidence region and 0.054 for the control.}
  \label{fig:intro-evidence}
\end{figure*}

The coastal scene in Fig.~\ref{fig:intro-evidence}(a) illustrates these two requirements. To tell which person is on the left, the model must first distinguish the pedestrian in white trousers from the cyclist in blue. Enlarged crops expose the clothing cues, while a contiguous view spanning both people preserves their relative positions. Guided search, attention-based cropping, and gradient-based retrieval offer ways to obtain detailed views~\cite{wu2024vstar,vicrop,groepl2026egg}. HiDe also preserves spatial structure when combining local regions~\cite{hide}. This raises two questions for a frozen VLM. Can its own response to a perturbation help select question-relevant regions, and how should those regions be presented so that the model can use them together?

A response to a local intervention measures sensitivity to the intervention. Its magnitude also depends on what the perturbation replaces and where it is applied. For example, replacing visual features on a person can produce a larger response than replacing the same number of features in a nearby area, but a large response could also occur at another visually informative location. Comparing regions with the same box geometry gives the candidate response a within-image reference. In Fig.~\ref{fig:intro-evidence}(b), the same feature perturbation yields a normalized response of 0.301 for the evidence region and 0.054 for its control. Across 100 annotated pairs on V*Bench, the target elicits the stronger response in 99 cases (Fig.~\ref{fig:paired-response}). A separate comparison asks whether the signal helps rank existing candidates by target coverage when all ranking rules use the same pool. Within the candidate pool generated by \rivet{}'s question-side interventions, matched-control ranking achieves higher top-1 target coverage than ranking by the original proposal scores.

Changing the selected regions can leave the answer unchanged. On HR-Bench, we hold the candidate pool and answering procedure fixed and change the ranking rule. The selected region set changes in 93.75\% of valid pairs, while the final answer changes in 6.88\% (Table~\ref{tab:ranking-diagnostic}). Different crops may show the same object or much of the same context. Conversely, even crops that contain the right objects can obscure their relation when presented independently. The fixed-region experiments therefore hold the selected evidence constant and vary the views used for answering.

We introduce \rivet{}, a training-free method that uses the same frozen VLM for localization and answering. It perturbs semantic spans in the question to construct spatial response maps and proposes regions at multiple scales. It then compares the response to the same visual feature replacement in each candidate and in geometrically matched regions. The selected evidence is presented through detail views and views that preserve the relative layout. For directional questions, scores from the applicable views are aligned to the original scene before aggregation. With Qwen3-VL-8B~\cite{qwen3vl}, \rivet{} improves V*Bench accuracy by 8.38 percentage points over direct answering and by 2.10 percentage points over HiDe~\cite{hide}.

Our contributions are as follows.
\begin{itemize}
\item We introduce a method for generating and scoring multiscale evidence proposals from a frozen VLM's responses to interventions on question spans. We further assess these proposals by comparing visual intervention responses with those of geometrically matched regions.
    \item We develop an evidence readout that combines local detail crops with layout-preserving views that place the selected regions in a common spatial frame. For directional comparisons, it aligns scores from different views to the original scene before combining them.
    \item We evaluate the full method on V*Bench and HR-Bench and use controlled comparisons to examine target coverage, changes in the final answer, and the effect of evidence presentation. With regions held fixed, organized readout improves spatial accuracy on V*Bench with both backbones in the readout ablation.
\end{itemize}
\section{Related Work}
\label{sec:related}

\subsection{Fine-grained visual question answering}
Visual question answering benchmarks differ in what they require the model to recover from an image. VQA v2 pairs questions with visually similar images that have different answers, reducing the usefulness of language priors~\cite{goyal2017vqav2}. GQA uses scene graphs to construct questions that compose object properties and relations~\cite{hudson2019gqa}. TextVQA requires reading text in natural scenes, and DocVQA evaluates questions whose answers depend on text and layout in document images~\cite{singh2019textvqa,mathew2021docvqa}. V*Bench evaluates fine-grained attributes and spatial relations, and HR-Bench distinguishes fine-grained single-instance and cross-instance perception~\cite{wu2024vstar,wang2024dc2}. In our experiments, these distinctions matter because a single detail crop can reveal an attribute, whereas comparing two instances may require recovering information from multiple regions.

\subsection{High-resolution encoding and visual search}
One approach to recovering small details is to retain more image information during encoding. Monkey divides high-resolution images into patches and combines local and global features~\cite{li2024monkey}. LLaVA-UHD encodes slices of varying size and uses a spatial schema to organize their tokens~\cite{guo2024llavauhd}. UReader applies shape-adaptive cropping to visually situated language tasks such as document and scene text understanding~\cite{ye2023ureader}. These methods address how high-resolution content reaches the model. At inference time, the question can further guide which parts of that content to inspect.

V* uses language-guided search to find targets in high-resolution images~\cite{wu2024vstar}. BVS uses an attention-derived prior and updates it with local observations to guide search across positions and scales~\cite{li2026bvs}. ViCrop selects crops from a model's attention or gradient maps, and EGG ranks regions using gradients of next-token predictive entropy with respect to visual embeddings~\cite{vicrop,groepl2026egg}. SLoFo uses a scan--locate--focus sequence for training-free detail perception, while SenseSearch learns to coordinate image search, text search, and cropping~\cite{ma2026slofo,chng2026sensesearch}. \rivet{} uses changes induced by question-side interventions to seed proposals, then measures region responses with matched within-image controls. With the pool fixed, we compare this ranking with the proposal score and a score based on HiDe's Token-wise Attention Decoupling (TAD) maps~\cite{hide}.

\subsection{Attribution and visual interventions}
Gradient-based attribution methods relate model outputs to image features. Integrated Gradients integrates gradients along a path from a reference input, and Grad-CAM weights convolutional feature maps with gradients of a target score~\cite{sundararajan2017ig,selvaraju2017gradcam}. Transformer attribution methods extend relevance estimation to self-attention and to models with separate streams or cross-attention~\cite{chefer2021transformer,chefer2021generic}. In visual question answering, VQA-HAT compares human attention with model attention, and HINT uses human importance annotations to supervise gradient-based sensitivity during training~\cite{das2016vqaattention,selvaraju2019hint}. Tests based on model or label randomization further show why visual agreement alone is insufficient to establish what a saliency map measures~\cite{adebayo2018sanity}.

Perturbation methods observe how predictions change after modifying the input. Meaningful Perturbation optimizes an input mask, while RISE estimates importance with randomized masks~\cite{fong2017perturbation,petsiuk2018rise}. Work on VLM internals uses interventions to trace information transfer during answering, restrict access to image tokens, or examine how visual tokens affect predicted boxes~\cite{basu2024tracing,kaduri2025vision,schaumloffel2026localization}. Counterfactual visual changes also serve different purposes in answering models. CSGR uses answer-distribution changes to label evidence for training, while Visual Contrastive Decoding compares predictions from original and distorted inputs to reduce hallucinations~\cite{jojic2026csgr,leng2024vcd}. In \rivet{}, comparing intermediate-state responses to matched regional perturbations is part of evidence selection at inference time.

\subsection{Spatial relations and evidence presentation}
Visual Spatial Reasoning and What's Up test sensitivity to spatial relations through image--text judgments and controlled changes in object positions~\cite{liu2023vsr,kamath2023whatsup}. VisMin tests minimal changes involving attributes and relations, while SpatialVLM uses spatial supervision to improve reasoning about scene geometry~\cite{awal2024vismin,chen2024spatialvlm}. AdaptVis adjusts attention concentration during decoding according to prediction confidence~\cite{chen2025spatial}. These studies motivate examining whether a model can use the relative positions of localized evidence after the objects have been identified.

The format in which regions are presented determines what spatial information is available to the model. Region interfaces use visual marks or explicit region references to connect image locations with language, as in Set-of-Mark, ViP-LLaVA, and Ferret~\cite{yang2023som,cai2024vipllava,you2024ferret}. DC$^2$ builds whole-image descriptions from local patches, and HiDe arranges selected regions into a compact view while retaining spatial structure~\cite{wang2024dc2,hide}. \rivet{} uses separate detail crops for recognition alongside views that preserve the arrangement of the selected regions. When a directional question is evaluated from transformed views, their scores are expressed in the original scene's coordinate frame so that each score supports the same directional alternatives.
\section{Method}
\label{sec:method}

\begin{figure*}[t]
  \centering
  \includegraphics[width=\textwidth]{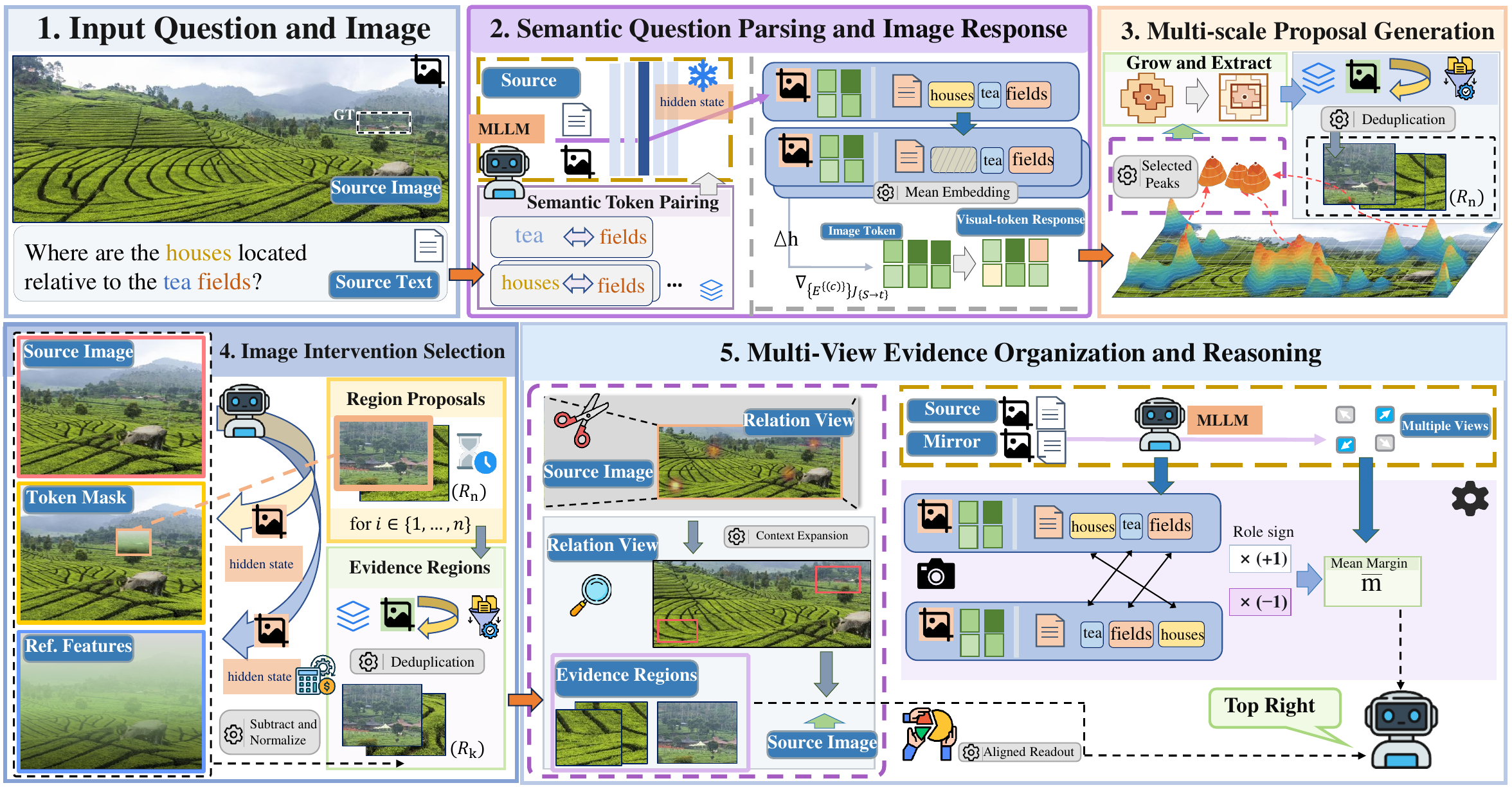}
  \caption{Overview of RIVEL. The tea-field scene illustrates semantic token pairing, multiscale proposal generation, region assessment through visual feature replacement, and evidence organization. The GT box serves only as a reference for the reader. The lower-right panel schematically illustrates the directional readout. View scores are aligned to the source frame before aggregation.}
  \label{fig:method-overview}
\end{figure*}

Given an image $I$, a question $q$, and answer options $\mathcal A$, \rivet{} uses a single frozen vision-language model to locate visual evidence and answer the question. Figure~\ref{fig:method-overview} illustrates the three stages. Question-side interventions produce spatial maps that seed region proposals. Image-side interventions compare candidate regions with geometric controls to select evidence. The selected regions are then presented in detail and layout views, with aligned multi-view readout for supported directional questions. We describe the intermediate-state formulation used with Qwen3-VL and InternVL3.5. For LLaVA, we use an option-score readout.  

\subsection{Question-Conditioned Region Proposals}
\label{sec:proposals}

\paragraph{From a question to intervention pairs.}
The frozen model parses the question stem into visual referents, their descriptors, and the information being requested. A relation can specify the target of an attribute question, as in \emph{What color is the cup next to the plate?}, or be the requested information itself, as in \emph{Is the cup to the left or right of the plate?} In the second case, the parse records the subject, reference, and directional axis. We ground the extracted phrases in the question tokens and form a set $\mathcal P_q$ of source spans and readout positions $(S,t)$. The source specifies which semantic information to alter, and the readout specifies where to measure the change. In Fig.~\ref{fig:method-overview}, we probe the representation of \emph{fields} by intervening separately on \emph{tea} and \emph{houses}.

\paragraph{Text intervention and visual attribution.}
Let $e$ denote the question embeddings and $X^{(c)}$ the visual features in stream $c$. We replace the embeddings in $S$ with the mean embedding of the question, obtaining $e_{\setminus S}$. For the intermediate hidden state $h_t$ at position $t$, the response and its attribution to stream $c$ are
\begin{equation}
\begin{aligned}
  \delta_{S,t} &= h_t(X,e_{\setminus S})-\operatorname{sg}[h_t(X,e)],\\
  J_{S,t} &= \tfrac12\operatorname{mean}(\delta_{S,t}^{\,2}),\\
  G_{S,t}^{(c)} &= \nabla_{X^{(c)}} J_{S,t}\odot
                    (X^{(c)}-X^{(c)}_{\mathrm{ref}}).
\end{aligned}
\label{eq:conditional-response}
\end{equation}
Here $X$ collects the visual streams, $X^{(c)}_{\mathrm{ref}}$ is a locally pooled visual reference, and $\operatorname{sg}$ keeps the clean state fixed during differentiation. The feature residual weights the gradient by how much visual information is present relative to the local reference. We align the streams on the spatial grid and average their attribution vectors to obtain $G_{S,t}$.

\paragraph{From response maps to a proposal pool.}
Multiple spans can lead into the same readout position. Let $\mathcal S_t^{-S}$ denote the other source spans paired with $t$. When this set is nonempty, we form a span-specific attribution
\begin{equation}
  \widetilde G_{S,t}=G_{S,t}
  -\frac{1}{|\mathcal S_t^{-S}|}
     \sum_{S'\in\mathcal S_t^{-S}}G_{S',t}.
  \label{eq:span-specific-response}
\end{equation}
With no alternative span, we use $G_{S,t}$ directly. From the resulting attribution field, we construct two spatial maps. The magnitude map highlights strong responses, while the local contrast map highlights responses that exceed their surroundings. We extract local maxima from both maps.
For a peak $u$ in either map $F$, a proposal at scale $\rho$ is the bounding box of the connected component containing $u$ within a local neighborhood $\mathcal N(u)$:
\begin{equation}
 b(u,\rho)=\operatorname{BBox}\!\left(
   \operatorname{CC}_{u}\{p\in\mathcal N(u) : F(p)\geq\rho F(u)\}
 \right).
 \label{eq:peak-growth}
\end{equation}
Varying $\rho$ retains both tight and broader supports around the same peak. Each proposal receives a score $P_b$ that combines the source-pair response, peak strength, within-box response density, and peak rank.We refer to ranking candidates by this initial score as \emph{proposal-score ranking}. We merge near-duplicate proposals, keep their highest proposal score, and record which source pairs support them. When both referents are grounded in the question, shortlisting
prioritizes coverage of both roles and spatial diversity.

\begin{figure}[!t]
  \centering
  \includegraphics[width=\columnwidth]{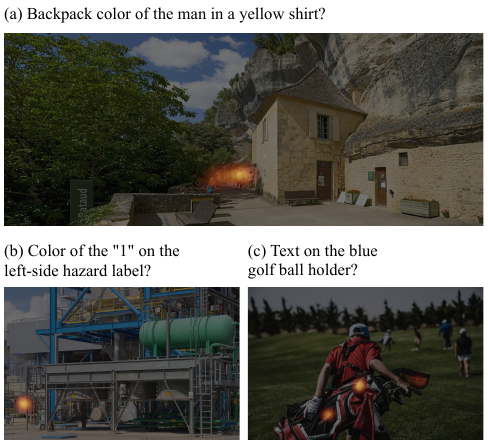}
  \caption{Question-conditioned intervention responses before region proposal generation. Brighter colors indicate stronger displayed responses within each image.}
  \label{fig:intervention-response-maps}
\end{figure}

Figure~\ref{fig:intervention-response-maps} illustrates how question-conditioned responses are distributed across the image before region proposals are generated.

\subsection{Matched-Control Region Assessment}
\label{sec:region-assessment}

\paragraph{Feature replacement and response normalization.}
A regional intervention measures how strongly a location affects the frozen model's question representation. Let $M_b$ be the mask of the visual tokens covered by box $b$. The perturbed features in each stream are
\begin{equation}
 X^{(c;b)}=(1-M_b^{(c)})\odot X^{(c)}
               +M_b^{(c)}\odot X^{(c)}_{\mathrm{ref}},
 \label{eq:feature-replacement}
\end{equation}
where the region is projected into each stream's grid. We retain the original question and measure $D_q(b)=\lVert h_q(X)-h_q(X^{(b)})\rVert_2$, with $h_q$ the intermediate state at the final question token. To obtain the normalized response $R_q(b)$, we normalize $D_q(b)$ by the full-grid intervention response $D_q(\Omega)$ for the same image and question, with an adjustment for the fraction $a_b$ of the grid covered by the region.

\paragraph{Matched contrast and evidence selection.}
A large response may also occur when a region of comparable extent is perturbed elsewhere in the scene. We translate $b$ within the same image to obtain low-overlap controls $\mathcal C(b)$ with matched box geometry. We apply Eq.~\ref{eq:feature-replacement} independently to the candidate and each control. We measure the response contrast between the candidate and its matched controls:
\begin{equation}
\Delta_q(b)=R_q(b)-\operatorname*{median}_{b'\in\mathcal C(b)}R_q(b').
\label{eq:matched-region-score}
\end{equation}
This contrast measures how much more strongly the model responds to perturbing the candidate than to perturbing comparable regions in the same image. To select a diverse set of evidence regions, we rank candidates using this contrast together with their proposal scores and the number of proposal sources that support them. Core boxes define the intervention footprint, while expanded context boxes define the content presented to the answerer. We suppress overlapping core boxes and deduplicate expanded context boxes.

\begin{table*}[t]
  \centering
  \caption{Answer accuracy (\%) on V*Bench and HR-Bench. Bold marks the best Overall result within each backbone and benchmark. Ties favor RIVEL.}
  \label{tab:main}
  \small
  \newcommand{\tablevenue}[2]{\nobreakspace(\citeyear{#1})\nobreakspace{\footnotesize\itshape\color{black!65}(#2)}}
  \newcommand{\score}[1]{{\normalsize #1}}
  \setlength{\tabcolsep}{3pt}
  \renewcommand{\arraystretch}{1.13}
  \begin{tabularx}{\textwidth}{@{}ll*{9}{>{\centering\arraybackslash}X}@{}}
    \toprule
    & & \multicolumn{3}{c}{\textbf{V*Bench}} & \multicolumn{3}{c}{\textbf{HR-Bench 4K}} & \multicolumn{3}{c}{\textbf{HR-Bench 8K}} \\
    \specialrule{0.45pt}{0.45ex}{0.95ex}
    \cmidrule[0.25pt](l{0.9em}r{0.9em}){3-4}\cmidrule[0.25pt](l{0.9em}r{0.9em}){6-7}\cmidrule[0.25pt](l{0.9em}r{0.9em}){9-10}
    \textbf{Model} & \textbf{Method} & \footnotesize Attr & \footnotesize Spa & {\normalsize Overall} & \footnotesize FSP & \footnotesize FCP & {\normalsize Overall} & \footnotesize FSP & \footnotesize FCP & {\normalsize Overall} \\
    \midrule
    LLaVA-v1.5-7B & Vanilla & \score{44.4} & \score{52.6} & \score{47.6} & \score{41.0} & \score{35.0} & \score{38.0} & \score{34.3} & \score{32.3} & \score{33.3} \\
    & HiDe\tablevenue{hide}{ICML'26} & \score{44.4} & \score{56.6} & \score{49.2} & \score{43.3} & \score{32.0} & \score{37.6} & \score{33.3} & \score{31.3} & \score{32.3} \\
    & EGG\tablevenue{groepl2026egg}{ECCV'26} & \score{58.3} & \score{57.9} & \score{58.1} & \score{55.8} & \score{31.8} & \score{43.8} & \score{43.0} & \score{32.3} & \score{\textbf{37.6}} \\
    & ViCrop\tablevenue{vicrop}{ICLR'25} & \score{--} & \score{--} & \score{56.0} & \score{--} & \score{--} & \score{42.3} & \score{--} & \score{--} & \score{33.9} \\
    & SLoFo\tablevenue{ma2026slofo}{CVPR'26} & \score{--} & \score{--} & \score{57.6} & \score{--} & \score{--} & \score{44.3} & \score{--} & \score{--} & \score{36.9} \\
    \rowcolor{black!22}
    & RIVEL & \score{58.3} & \score{57.9} & \score{\textbf{58.1}} & \score{57.3} & \score{33.0} & \score{\textbf{45.1}} & \score{40.0} & \score{31.5} & \score{35.8} \\
    \midrule
    Qwen3-VL-8B & Vanilla & \score{83.5} & \score{77.6} & \score{81.2} & \score{78.3} & \score{61.3} & \score{69.8} & \score{67.3} & \score{59.5} & \score{63.4} \\
    & HiDe\tablevenue{hide}{ICML'26} & \score{89.6} & \score{84.2} & \score{87.4} & \score{77.8} & \score{62.8} & \score{70.3} & \score{67.3} & \score{60.5} & \score{63.9} \\
    & EGG\tablevenue{groepl2026egg}{ECCV'26} & \score{87.0} & \score{84.2} & \score{85.9} & \score{82.5} & \score{69.5} & \score{76.0} & \score{73.5} & \score{65.5} & \score{69.5} \\
    \rowcolor{black!22}
    & RIVEL & \score{88.7} & \score{90.8} & \score{\textbf{89.5}} & \score{83.5} & \score{69.8} & \score{\textbf{76.6}} & \score{75.0} & \score{65.3} & \score{\textbf{70.1}} \\
    \midrule
    InternVL3.5-8B & Vanilla & \score{69.6} & \score{71.1} & \score{70.2} & \score{71.5} & \score{56.0} & \score{63.8} & \score{62.3} & \score{53.8} & \score{58.0} \\
    & HiDe\tablevenue{hide}{ICML'26} & \score{82.6} & \score{82.9} & \score{82.7} & \score{82.5} & \score{57.5} & \score{70.0} & \score{71.3} & \score{56.5} & \score{63.9} \\
    & EGG\tablevenue{groepl2026egg}{ECCV'26} & \score{82.6} & \score{80.3} & \score{81.7} & \score{79.3} & \score{59.8} & \score{69.5} & \score{67.8} & \score{58.0} & \score{62.9} \\
    \rowcolor{black!22}
    & RIVEL & \score{85.2} & \score{80.3} & \score{\textbf{83.2}} & \score{87.0} & \score{57.8} & \score{\textbf{72.4}} & \score{77.8} & \score{54.3} & \score{\textbf{66.0}} \\
    \bottomrule
  \end{tabularx}
\end{table*}

\subsection{Evidence Organization and Answering}
\label{sec:evidence-readout}

\paragraph{Detail views and a shared spatial frame.}
A local crop exposes cues for identifying a referent, such as clothing color or texture. Independent crops omit the locations of other referents, and their order as model inputs carries no spatial meaning. For joint readout, we crop a single bounding window enclosing the selected context boxes. For a set $\mathcal B$ of such boxes, this window is
\begin{equation}
 b_{\cup}=\bigl(\min_{b\in\mathcal B}x_b^-,
                \min_{b\in\mathcal B}y_b^-,
                \max_{b\in\mathcal B}x_b^+,
                \max_{b\in\mathcal B}y_b^+\bigr),
 \label{eq:contiguous-layout}
\end{equation}
before boundary expansion and clipping. The contiguous view retains intervening pixels and the relative positions of the regions in a single crop. The frozen model receives the scene and the distinct evidence views, with redundant crops omitted.

\paragraph{Compact evidence for directional comparisons.}
For directional readout, we pair a marked scene with a compact layout of the selected regions. Following the empty-interval compaction used in HiDe~\cite{hide}, we merge overlapping regions, project their support onto each image axis, and remove intervals without evidence. If $\mathcal U_x$ and $\mathcal U_y$ are the unions of the occupied intervals, a source point $(x,y)$ is placed at
\begin{equation}
 (x',y')=\bigl(\lvert\mathcal U_x\cap(-\infty,x)\rvert,
               \lvert\mathcal U_y\cap(-\infty,y)\rvert\bigr),
 \label{eq:compact-layout}
\end{equation}
where $|\cdot|$ denotes interval length. This mapping keeps the order of the occupied intervals and the pixels within each region. The marked scene retains the original separation between regions.

\paragraph{Directional multi-view readout.}
A directional question defines a subject, a reference, and an axis. We form language views by exchanging the referents and reordering the direction words. Exchanging the referents reverses the direction, while changing the word order preserves it. For left--right questions, we also reflect the marked scene and its compact evidence view horizontally. Reflection reverses the horizontal direction. The frozen model returns the difference $\ell_v$ between the logits of the two answer tokens for each view $v$. Let $\eta_v$ map the option order to the positive direction of the original axis. Let $r_v$ indicate a referent swap and $f_v$ a reflection that reverses the queried axis. We align the margins before aggregating:
\begin{equation}
 \sigma_v=\eta_v(-1)^{r_v+f_v},\qquad
 M=\frac{1}{|\mathcal V|}\sum_{v\in\mathcal V}\sigma_v\ell_v .
 \label{eq:aligned-directional-margin}
\end{equation}
For example, a positive rightward margin after a referent swap supports a leftward answer to the original question. The sign of $M$ gives the direction supported by the pooled views. We use the aligned margins and their pooled score to select an option in $\mathcal{A}$.
\section{Experiments}
\label{sec:experiments}

\subsection{Evaluation Setup and Main Results}

We evaluate \rivet{} on V*Bench~\cite{wu2024vstar} and the 4K and 8K subsets of HR-Bench~\cite{wang2024dc2} with LLaVA-v1.5-7B~\cite{liu2024llava}, Qwen3-VL-8B~\cite{qwen3vl}, and InternVL3.5-8B~\cite{internvl35}. V*Bench evaluates attribute recognition and spatial reasoning.

Table~\ref{tab:main} shows that \rivet{} improves over direct answering across all three backbones. Compared with the strongest baseline for each backbone, it improves overall accuracy on HR-Bench 4K for all three and on HR-Bench 8K for Qwen3-VL and InternVL3.5. On V*Bench with Qwen3-VL-8B, RIVEL improves over HiDe by
2.1 percentage points overall and 6.58 percentage points on spatial
questions. Their attribute accuracies differ by less than one
percentage point. On HR-Bench 8K, RIVEL improves overall accuracy over EGG with both Qwen3-VL-8B and InternVL3.5-8B. In both comparisons, accuracy is higher on fine-grained single-instance perception (FSP) and lower on fine-grained cross-instance perception (FCP). Thus, the overall gains on HR-Bench 8K are driven by single-instance perception in these comparisons. The following experiments examine how intervention responses guide region selection and how the model uses selected evidence to answer.

\subsection{Paired Responses on Annotated Evidence}
\label{sec:paired-response}

A large intervention response measures the model's sensitivity to a region. To test whether this sensitivity is informative about location, we compare annotated targets with same-size controls in the same V*Bench image, applying identical feature replacements to both regions. Targets yield stronger responses in 99 of 100 pairs. Positive gaps are common for both question types, with a median gap of 0.461 for attribute questions and 0.247 for spatial questions (Fig.~\ref{fig:paired-response}). This paired separation motivates using the response to rank candidates during inference.

\begin{figure}[!t]
\input{fig/p3}
\end{figure}

\subsection{From Region Selection to Answering}
\label{sec:ranking-experiment}

The paired-region experiment measures how the model responds to
perturbations of annotated targets. We next ask whether this response
helps rank candidate regions that cover those targets. On 168 questions
with target-box annotations, we hold the candidate pool fixed and
compare the original proposal score, the matched-control score, and
a score from HiDe's TAD attention maps. We use each ranking to evaluate
both its core boxes and their corresponding context boxes.

\begin{figure}[t]
  \centering
  \includegraphics[width=\columnwidth]{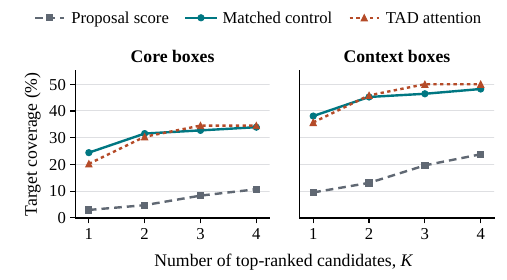}
  \caption{Target coverage for three rankings of the same candidate pool generated by \rivet{}'s question-side interventions.
  A question counts as covered if at least one of the top-$K$ boxes
  covers at least half of the annotated target area. Each ranking is
  evaluated on both the core boxes and their corresponding context
  boxes.}
  \label{fig:ranking-target-coverage}
\end{figure}

Matched-control ranking raises top-1 target coverage from 2.98\% to
24.40\% for core boxes and from 9.52\% to 38.10\% for context boxes
relative to the proposal score
(Fig.~\ref{fig:ranking-target-coverage}). It also has higher top-1
coverage than TAD attention, which reaches 20.24\% and 35.71\%,
respectively. The two rankings are close at $K=2$, and TAD attention
covers more targets at $K=3$ and $K=4$ for both box types.

Several crops can show the same object or provide similar context, so
changes in which regions rank highly may have a smaller effect on
predictions. We test this on HR-Bench by fixing the proposal pool and
answering procedure. We compare proposal-score ranking with three
rules that share the auxiliary proposal terms and use either the
candidate response, the control response, or their matched contrast.

Matched-control ranking changes the selected region set in 93.75\% of
valid pairs and the final answer in 6.88\%
(Table~\ref{tab:ranking-diagnostic}). It yields nine additional correct
answers over proposal-score ranking on HR-Bench (+0.56 percentage
points). Response-only and control-only ranking show a similar gap
between region and answer changes. These comparisons isolate the effect
of changing the ranking after question-side interventions have generated
the candidate pool. We next hold the selected regions fixed to test how
their presentation affects answering.

\begin{table}[!htb]
\centering
\small
\caption{Ranking diagnostics on HR-Bench with Qwen3-VL-8B.
All rows use the same candidate pool generated by \rivet{}'s
question-side interventions and the same answering procedure.
The Proposal score row orders these candidates by their original
proposal scores. Regions and Answers report change rates (\%)
relative to proposal-score ranking over valid pairs. Acc. is strict
accuracy (\%), and $\Delta$ is the difference from proposal-score
ranking in percentage points.}
\label{tab:ranking-diagnostic}
\setlength{\tabcolsep}{2pt}
\renewcommand{\arraystretch}{1.12}
\begin{tabular*}{\columnwidth}{@{\extracolsep{\fill}}lcccc@{}}
\toprule
Ranking rule & Regions & Answers & Acc. & $\Delta$ \\
\midrule
Proposal score  & --    & --   & 70.56 & -- \\
Response-only   & 94.19 & 7.31 & 70.56 & $\phantom{+}0.00$ \\
Control-only    & 93.87 & 7.70 & 69.75 & $-0.81$ \\
Matched control & 93.75 & 6.88 & 71.12 & $+0.56$ \\
\bottomrule
\end{tabular*}
\end{table}

\begin{figure}[tb]
  \centering
  \includegraphics[width=0.90\columnwidth]{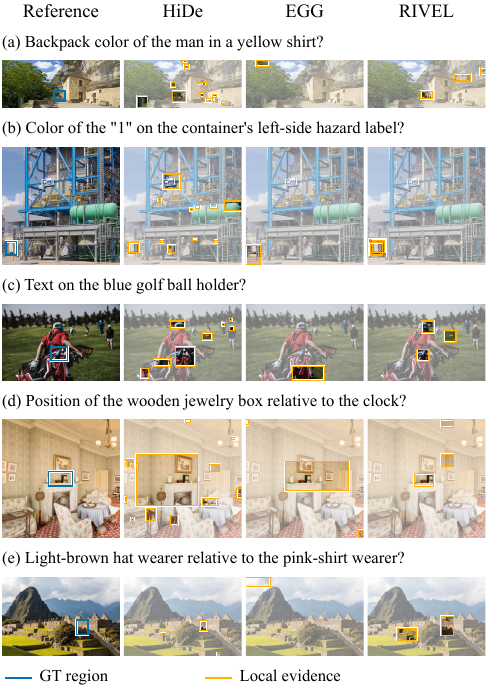}
 \caption{Comparison of selected local evidence on HR-Bench.
Blue boxes in the reference column mark the annotated targets.
Orange boxes mark the regions selected by each method in the source image.}
  \label{fig:qualitative-comparison}
\end{figure}

Figure~\ref{fig:qualitative-comparison} compares the regions selected
by HiDe, EGG, and \rivet{} for five HR-Bench questions. The first
three examples correspond to the response maps in
Fig.~\ref{fig:intervention-response-maps}. In panels (a)--(c), the
regions selected by \rivet{} cover the queried details, including
the backpack, the hazard label, and the blue golf-ball holder.
Together, the response maps and selected boxes illustrate how
question-side interventions guide proposal generation and how
matched-control scoring refines the selection. In panel (e),
\rivet{} selects separate regions around the two people whose
positions must be compared. In the fixed-pool analysis earlier in
this section, matched-control scoring increases top-1 target
coverage over ranking by the initial proposal scores.

\raggedbottom

\subsection{Using Selected Evidence in Context}
\label{sec:evidence-ablation}

We hold the selected regions fixed on V*Bench and vary how they are presented to the model (Table~\ref{tab:readout-components}). With regions selected by RIVEL, appending a contiguous layout crop to the full scene and independent detail crops raises overall accuracy from 83.77\% to 84.82\%. Spatial accuracy remains at 76.32\%. With regions selected by HiDe, the same layout-only comparison yields a spatial change of $-1.32$~pp (paired 95\% CI $[-6.58,2.63]$).

\begin{table}[!tb]
\centering
\small
\caption{Fixed-region readout ablations on V*Bench with Qwen3-VL-8B. The independent-crop setting uses the full scene and separate detail crops. In the layout-only comparison, we keep the prompt and single readout fixed and append a contiguous crop when distinct. Organized readout uses the full evidence organization and answering module in Sec.~\ref{sec:evidence-readout}. Entries are accuracies (\%).}
\setlength{\tabcolsep}{3.5pt}
\renewcommand{\arraystretch}{1.12}
\begin{tabularx}{\columnwidth}{@{}X*{3}{>{\centering\arraybackslash}p{.125\columnwidth}}@{}}
\toprule
Readout & Overall & Attr. & Spatial \\
\midrule
\multicolumn{4}{@{}l}{\emph{RIVEL regions (matched-control ranking)}} \\
\quad Independent crops & 83.77 & 88.70 & 76.32 \\
\quad Independent crops + layout & 84.82 & 90.43 & 76.32 \\
\quad Independent crops + multi-view & 85.86 & 88.70 & 81.58 \\
\quad Organized readout & \textbf{89.53} & 88.70 & \textbf{90.79} \\
\midrule
\multicolumn{4}{@{}l}{\emph{Fixed EGG regions}} \\
\quad Independent crops & 84.29 & 87.83 & 78.95 \\
\quad Organized readout & \textbf{87.43} & 88.70 & \textbf{85.53} \\
\midrule
\multicolumn{4}{@{}l}{\emph{Fixed HiDe attention regions}} \\
\quad Independent crops & 85.86 & 88.70 & 81.58 \\
\quad Independent crops + layout & 85.34 & 88.70 & 80.26 \\
\bottomrule
\end{tabularx}
\label{tab:readout-components}
\end{table}

We then compare evidence formats under the same multi-view readout. Applying this readout to independent crops raises spatial accuracy from 76.32\% to 81.58\%. With the selected regions and readout fixed, presenting the regions in organized evidence views further raises spatial accuracy to 90.79\%, a gain of 9.21~pp over independent crops with multi-view readout. The organized views give the model a shared spatial frame in which to identify the objects and compare their positions.

To examine whether this benefit extends to regions selected by another method, we compare the two readout settings using the same EGG regions. Organized readout improves spatial accuracy from 78.95\% to 85.53\% and overall accuracy from 84.29\% to 87.43\%. The spatial gain therefore extends to evidence selected by EGG.

\subsection{Effects of Ranking and Evidence Readout}
\label{sec:ranking-readout}

On V*Bench, we first fix the local readout and compare proposal-score
and matched-control ranking on two frozen backbones. We then fix
the regions selected by matched-control ranking and compare the
local and organized readouts (Table~\ref{tab:evidence-ablation}).

With local readout, matched-control ranking changes overall accuracy
from 82.20\% to 83.77\% on Qwen3-VL-8B and from 78.53\% to 78.01\%
on InternVL3.5-8B. With the matched-control regions fixed,
organized readout improves overall accuracy by 5.76 percentage
points on Qwen3-VL-8B and 5.24 percentage points on InternVL3.5-8B.
Spatial accuracy rises from 76.32\% to 90.79\% on Qwen3-VL-8B
and from 67.11\% to 80.26\% on InternVL3.5-8B.

\begin{table}[!tb]
\centering
\small
\caption{Ranking and readout ablations on V*Bench with two frozen
backbones. For each backbone, both ranking rules use the same candidate
pool generated by \rivet{}'s question-side interventions. Local uses
a single readout with independent crops. Organized uses the full
evidence readout from Table~\ref{tab:readout-components}.
Entries are accuracies (\%).}
\setlength{\tabcolsep}{3.5pt}
\renewcommand{\arraystretch}{1.12}
\begin{tabularx}{\columnwidth}{@{}Xl*{3}{>{\centering\arraybackslash}p{.125\columnwidth}}@{}}
\toprule
Ranking & Readout & Overall & Attr. & Spatial \\
\midrule
\multicolumn{5}{@{}l}{\emph{Qwen3-VL-8B}} \\
Proposal score  & Local     & 82.20 & 88.70 & 72.37 \\
Matched control & Local     & 83.77 & 88.70 & 76.32 \\
Matched control & Organized & \textbf{89.53} & 88.70 & \textbf{90.79} \\
\midrule
\multicolumn{5}{@{}l}{\emph{InternVL3.5-8B}} \\
Proposal score  & Local     & 78.53 & 83.48 & 71.05 \\
Matched control & Local     & 78.01 & \textbf{85.22} & 67.11 \\
Matched control & Organized & \textbf{83.25} & \textbf{85.22} & \textbf{80.26} \\
\bottomrule
\end{tabularx}
\label{tab:evidence-ablation}
\end{table}

\section{Conclusion}
\label{sec:discussion-conclusion}

\rivet{} uses question-side interventions to generate and score multiscale evidence proposals, and compares regional intervention responses with matched controls to refine the selection. It organizes the selected regions for answering with the same frozen vision-language model. Annotated evidence tends to elicit stronger
responses than geometrically matched controls
(Fig.~\ref{fig:paired-response}). Within a shared candidate pool,
matched-control ranking improves top-1 target coverage over
proposal-score ranking (Fig.~\ref{fig:ranking-target-coverage}).
Changing the ranking alters the selected regions much more often
than it alters the final answer (Table~\ref{tab:ranking-diagnostic}).
The fixed-region comparisons then test how the model uses the
selected evidence to answer.

On V*Bench, switching from proposal-score to matched-control ranking
under local readout produces a small overall gain on Qwen3-VL-8B
and a small decline on InternVL3.5-8B. With the matched-control
regions fixed, organized readout improves overall and spatial
accuracy on both backbones. On Qwen3-VL-8B, it also improves
spatial accuracy when the regions come from EGG. The HR-Bench
results report the performance of the complete pipeline, while
the varying results on cross-instance questions leave open how
broadly the spatial readout gains carry over. Measuring coverage of both the target and its reference would help
assess whether the selected regions support cross-instance spatial reasoning.
\par
\section*{LLM Usage Statement}
ChatGPT (OpenAI) assisted with research discussion and preparation of experiment and audit scripts. It also assisted with manuscript drafting and editing, bibliographic lookup, LaTeX source organization, and generation of the two vector diagrams from project records. The pretrained VLMs studied in this work were used for question-conditioned inference, candidate assessment, and answering, as described in the method.

{
    \small
    \bibliographystyle{ieeenat_fullname}
    \bibliography{main}
}

\end{document}